\documentclass[11pt,a4paper]{article}
\usepackage[utf8]{inputenc}
\usepackage[T1]{fontenc}
\usepackage{newtxtext,newtxmath}
\usepackage[british]{babel}
\usepackage[a4paper,margin=2.3cm]{geometry}
\usepackage{amsmath,graphicx,booktabs,multirow}
\usepackage[dvipsnames]{xcolor}
\usepackage[numbers,sort&compress]{natbib}
\usepackage{xurl}
\usepackage[colorlinks=true,linkcolor=blue,citecolor=blue,urlcolor=blue]{hyperref}
\usepackage{cleveref}
\newcommand{\keywords}[1]{\par\medskip\noindent\textbf{Keywords:} #1}
\title{Fact-Checking in Türkiye: A Large-Scale Computational Analysis of Institutional Practices and Content}
\author{Enes Altuncu\\[0.4em]
\small Department of Computer Engineering, Faculty of Engineering\\
\small Istanbul University-Cerrahpaşa, Istanbul, Türkiye\\
\small \href{mailto:enes.altuncu@iuc.edu.tr}{enes.altuncu@iuc.edu.tr} \quad ORCID: \href{https://orcid.org/0000-0002-1362-9700}{0000-0002-1362-9700}}
\date{}
\begin{document}
\maketitle
\begin{abstract}
Fact-checking is an increasingly prominent public-interest practice, yet systematic evidence on the content and practices of fact-checking organisations remains limited. This study examines the Turkish fact-checking ecosystem by comparing signatories of the International Fact-Checking Network (IFCN), non-signatories, and the state-run Centre for Countering Disinformation (DMM), using English-language IFCN and/or European Fact-Checking Standards Network (EFCSN) members as a reference group. It draws on three datasets comprising 136,688 claim-level records (18,576 Turkish and 118,112 English-language). Combining metadata analysis with full-text natural language processing, including manually validated multilingual claim matching and cross-lingual topic modelling, the study examines publication patterns, verdicts, claim overlap, topics, actors, language, tone, and verification depth. It also assesses whether group differences persist after accounting for topic and year. The two Turkish independent groups share broadly similar thematic agendas but differ in how finely they classify claims. Non-signatories classify 98\% of substantively labelled claims as false, whereas IFCN signatories, largely Teyit, also publish the type of manipulation, so that 39\% of their ratings, false in their own labels, are classified as \emph{misleading}. Organisations generally agree on whether to reject matched claims, although this largely reflects the prevalence of rejected claims, and their differences in the specific verdict category mainly reflect this finer classification. The DMM stands apart through its brief refutations, uniformly false verdicts, and a narrower, less diverse topical agenda. Claim overlap across organisations is limited, while the Turkish independent groups respond rapidly to major domestic events, particularly the Kahramanmaraş earthquakes and the 2023 general elections. Most group contrasts remain similar after adjustment for topic and year, although differences in readability and tone are not consistent across organisations within each group. Given the small number of organisations in each Turkish group, the findings are descriptive and do not establish causal effects of IFCN membership or institutional type.
\end{abstract}
\section{Introduction}
\label{Int}

Fact-checking has become a visible public-interest response to misinformation. Networks such as the International Fact-Checking Network (IFCN) and the European Fact-Checking Standards Network (EFCSN) promote transparency and methodological rigour through shared standards, but whether affiliation with them corresponds to consistent practices is an empirical question. The question is pertinent in Türkiye, where independent organisations with and without IFCN accreditation operate alongside the state-run Centre for Countering Disinformation (DMM)~\citep{guden2026}.

Evidence on Turkish fact-checking remains fragmented, relying on small corpora, single organisations, or case studies~\citep{unver2020, karadag2020, geyik2025}, whereas recent ecosystem-level datasets allow larger comparisons, both internationally~\citep{quelle2025, altuncu2025} and in Türkiye, where FACTurk covers accredited and non-accredited organisations~\citep{altuncu2026}. This study combines FACTurk, the DMM's disinformation bulletins, and FACTors into four comparison groups: Turkish IFCN signatories (TR-IFCN), Turkish non-signatories (TR-nonIFCN), the DMM (TR-State), and English-language IFCN and/or EFCSN members (EN-FCN) as an international reference.

The study makes two contributions. Empirically, it provides a large-scale, content-based comparison of the main organisational types in the Turkish ecosystem within an international context. Methodologically, it harmonises heterogeneous corpora into claim- and document-level units, matches claims across organisations and languages with manually validated multilingual semantic matching, and models topics jointly in Turkish and English without letting the larger English corpus dominate, complemented by Turkish-specific linguistic measures in a reusable pipeline. As each Turkish group comprises few organisations, the analysis is descriptive, emphasising effect sizes and the consistency of differences across organisations. It addresses the following research questions (RQs):

\begin{itemize}
\item[] \textbf{RQ1:} How do the groups differ in the volume, temporal continuity, and responsiveness of their fact-checking output?
\item[] \textbf{RQ2:} How do the groups differ in their verdict distributions, classification practices, and agreement when evaluating overlapping claims?
\item[] \textbf{RQ3:} To what extent do the groups overlap in the claims they examine, and how do their thematic coverage, actor references, and semantic content differ?
\item[] \textbf{RQ4:} How do the groups differ in linguistic complexity, readability, sentiment, and the depth of their verification explanations?
\item[] \textbf{RQ5:} Do the observed group differences persist when topic and publication year are held constant, and are they consistent across the organisations within each group?
\end{itemize}

\section{Related work}
\label{sec:related_work}

Research on fact-checking has focused predominantly on English-language sources, examining the growth of fact-checking~\citep{graves2016} and the production and verdict practices of fact-checking organisations~\citep{altuncu2025}. Computational work has also matched fact-checked claims across languages: Quelle et al.~\citep{quelle2025} used multilingual sentence embeddings to trace the same claims across fact-checks and to measure their prevalence and spread, an approach related to the claim matching used here.

Research on Türkiye is limited, partly owing to a lack of large-scale data. The EDAM report~\citep{unver2020} surveys the ecosystem and its institutional landscape, \citet{karadag2020} compared the structures and verification practices of Doğruluk Payı and Teyit through interviews, and \citet{geyik2025} examined how Teyit and AA Teyit Hattı addressed 167 religious claims, and \citet{guden2026} assessed the impartiality of the DMM. Claim-level resources for automated fact-checking in Turkish, such as TrClaim-19~\citep{kartal2020}, SOSYalan~\citep{guler2023}, TR\_FaRe\_News~\citep{koru2024}, and FCTR~\citep{cekinel2024}, and cross-lingual work with large language models~\citep{toktay2026} support method development but do not characterise the practices of fact-checking organisations. FACTurk~\citep{altuncu2026} provides such a resource for accredited and non-accredited organisations, and the compiled DMM bulletins add a state-run perspective, so that, together with FACTors~\citep{altuncu2025}, independent, state-run, and international fact-checking can be compared.

\section{Data and methods}
\label{sec:methodology}

\subsection{Datasets and comparison groups}
\label{sec:data}

FACTurk~\citep{altuncu2026} comprises 15,766 Turkish-language reports published in 2009--2026 by six independent organisations: the IFCN signatories Teyit, Doğrula, and Doğruluk Payı (\textbf{TR-IFCN}) and the non-signatories Malumatfuruş, Yalansavar, and Günün Yalanları (\textbf{TR-nonIFCN}). The DMM dataset\footnote{\url{https://huggingface.co/datasets/iletisim/dezenformasyon-bultenleri}} contains 2,810 refuted claims from 161 bulletins of the Centre for Countering Disinformation, a unit of the Directorate of Communications of the Presidency of the Republic of Türkiye (\textbf{TR-State}). FACTors~\citep{altuncu2025} comprises 118,112 claims from 117,993 English-language reports published in 1995--2025 by 39 IFCN and/or EFCSN members (\textbf{EN-FCN}), which serve as an international reference. FACTurk and FACTors are claim-level datasets in which each record holds a claim together with the metadata, full text, and verdict of its report.

\subsection{Data preprocessing}
\label{sec:preprocessing}

In each DMM entry, the quoted claim heading (e.g.\ \emph{``\ldots'' İddiası}) was taken as the claim and the remainder, comprising the verdict statement and the refutation, as the full text. The table of contents that the extraction had merged into 299 claims, mostly the first entries of an issue, was removed, and 35 records whose claim could not be isolated were excluded from all analyses except the verdict distributions. Verdicts follow the six normalised categories of FACTurk and FACTors, \emph{true}, \emph{false}, \emph{misleading}, \emph{mixed (partially true)}, \emph{unverifiable}, and \emph{other}, the first five being substantive; \emph{other} includes reports without a published verdict, such as 956 Malumatfuruş reports. Doğruluk Payı's \emph{Kısmen Yanlış} (partly false; 225 claims), was treated as \emph{mixed}, and all DMM records, labelled \emph{Yanlış}, as \emph{false}. For Teyit and Doğrula, FACTurk derives \emph{misleading} from the type of manipulation published alongside the verdict \emph{Yanlış} (false; 4,054 reports).

Claim-level analyses use the claims, and full-text analyses use documents, that is, reports or DMM bulletin entries, with the claims of a FACTors report merged into a single document. As all reports contain full texts, the full-text analyses cover all 15,766 FACTurk and 117,993 FACTors reports and 2,775 DMM entries, and the verdict analyses exclude documents without a substantive verdict (956 Malumatfuruş and 1,089 FACTors reports). The DMM bulletins are not individually dated (the series spans 2022--2026), so TR-State is excluded from the temporal analyses. \Cref{tab:corpus} summarises the corpus.

\begin{table}[ht]
\centering
\caption{Corpus composition by comparison group.}
\label{tab:corpus}
\small
\begin{tabular}{lrrrr}
\toprule
 & TR-IFCN & TR-nonIFCN & TR-State & EN-FCN \\
\midrule
Organisations & 3 & 3 & 1 & 39 \\
Period & 2015--2026 & 2009--2026 & 2022--2026$^{a}$ & 1995--2025 \\
Claims & 10,410 & 5,356 & 2,810 & 118,112 \\
Documents & 10,410 & 5,356 & 2,775 & 117,993 \\
\bottomrule
\multicolumn{5}{l}{\footnotesize $^{a}$ Period of the bulletin series; individual bulletins are not dated.}
\end{tabular}
\end{table}

\subsection{Analytical approach}
\label{sec:analyses}

\subsubsection{Production}

Production was described by annual volumes, each organisation's share of its group, and the continuity of monthly output (median and coefficient of variation of monthly volumes, share of active months, and dormant spells of at least three months without a report), computed over complete calendar years.

\subsubsection{Verdict distributions}

Verdict distributions were compared with $\chi^2$ tests and Cramér's $V$, verdict diversity was measured by the Shannon entropy of the substantive verdicts, and each organisation's share of false verdicts was reported with Wilson 95\% intervals~\citep{wilson1927}.

\subsubsection{Overlapping claims}

Claims were compared as raw strings, as normalised strings (lower-cased, without punctuation, at least 20 characters), and semantically. For semantic matching, the claims were lower-cased, following Turkish rules for Turkish claims, since some sources use title case and the encoder is case-sensitive, and encoded with \texttt{paraphrase-multilingual-\allowbreak MiniLM-L12-v2}~\citep{reimers2019}. Cosine similarities were computed between \emph{nodes}, the seven Turkish organisations and EN-FCN as one aggregated node, and overlap was measured as the share of claims with a counterpart above 0.86, a heuristic, moderately inclusive threshold for paraphrases of the same claim, with 0.80 and 0.90 examined for sensitivity. Claims that are each other's most similar counterpart above the threshold form node-level mutual nearest-neighbour (MNN) pairs, which were linked into claim clusters. Applied between the four groups, the same procedure yields the group-level MNN pairs used for group overlap and verdict agreement; the two sets differ, as a claim's nearest neighbour in a group need not be its nearest neighbour in each of the group's organisations.

Precision was estimated from 175 node-level MNN pairs, which a single annotator classified as referring to the same claim, to different claims, or as undecidable (excluded). The sample was stratified by combination of groups, with about 25 pairs each or all pairs where fewer were available, and, proportionally, by whether a pair was also matched without lower-casing, as an earlier annotation of such pairs was reused. Precision is the stratum-weighted share of decidable pairs referring to the same claim, with 95\% intervals from 10,000 bootstrap resamples drawn within strata, and the overall precision weights the combinations by their numbers of node-level MNN pairs.

Responsiveness to claims was measured on clusters with dated records from at least two nodes, as the share of clusters in which each node verified the claim first, which favours the 39 organisations of the EN-FCN node, and as the lags of later verifications, both overall and within \emph{30-day episodes}, which exclude later recirculations. Verdict agreement on the group-level MNN pairs was measured by raw agreement and Cohen's $\kappa$ over the five substantive categories and over rejection (\emph{false} or \emph{misleading}) versus non-rejection (\emph{true} or \emph{mixed}).

\subsubsection{Thematic and semantic characteristics}

Topics were modelled with BERTopic~\citep{grootendorst2022}, using UMAP~\citep{mcinnes2018} (five dimensions, 15 neighbours, cosine distance), HDBSCAN~\citep{mcinnes2017} (minimum cluster size of 50, no merging of topics), and class-based TF--IDF over unigrams and bigrams after language-specific lower-casing and stop-word removal. Documents were clustered on embeddings of their title and first 128 tokens, and the topic terms were derived from the full texts. To keep the English corpus from dominating, the model was fitted on all Turkish documents and 11,215 EN-FCN reports sampled by organisation (proportionally, with at least 100 each), 29,756 documents in total, and the remaining EN-FCN documents were assigned by HDBSCAN's approximate prediction. HDBSCAN leaves documents outside dense regions, such as those on one-off claims, as outliers, which were excluded from the topic distributions. Lowering its \emph{min\_samples} parameter (10 or 5) reduced the outliers only slightly while fragmenting the topics and lowering their stability, so the default was retained; as a robustness check, all outliers were instead assigned to the topic with the most similar centroid embedding. Topic distributions were compared with the Jensen--Shannon divergence (JSD, base 2) with bootstrap intervals from 200 resamples, and stability was assessed by refitting with three further seeds. Attention to five events, the COVID-19 pandemic, the Russian invasion of Ukraine, the Kahramanmaraş earthquakes, the 2023 general elections, and Israel's occupation of Gaza, was traced from six months before to twelve months after each event through the monthly share of topics with event keywords among their top terms, excluding one English boilerplate topic whose terms incidentally included \emph{vaccine} and \emph{Ukraine}.

Persons, organisations, and locations were recognised in the claims with NER models fine-tuned from BERT models for Turkish\footnote{\url{https://huggingface.co/akdeniz27/bert-base-turkish-cased-ner}} and English\footnote{\url{https://huggingface.co/dslim/bert-base-NER}}. The forms recognised in at least three claims formed a gazetteer developed for this study, matched in the full texts by greedy longest match over $n$-grams of up to four tokens; as tokens end at apostrophes, inflected Turkish proper nouns (e.g.\ \emph{Erdoğan'ın}) match their base form. Recognition noise was reduced by confidence and capitalisation filters, the removal of ambiguous given names and the organisations' own names, and the merging of partial person names into full names. The most frequent and, by weighted log-odds ratios~\citep{monroe2008}, most distinctive entities were derived for each group, together with the share of Turkish documents mentioning actors of the governing alliance or the opposition, as defined at the 2023 general elections and applied to the whole period as a simplification. The governing alliance comprises Recep Tayyip Erdoğan, the AK Parti, the MHP, and current and former cabinet members, and the opposition the CHP, the İYİ Parti, the HDP/DEM Parti, the smaller opposition parties, and their leading figures (the full list of 25 actors is provided with the analysis code).

Semantic similarity was assessed through organisation and group centroids of the document embeddings, average-linkage clustering of the organisation centroids, silhouette scores of the group labels, the group composition of each document's ten nearest neighbours, and a bootstrap test of whether TR-State is closer to TR-IFCN or to TR-nonIFCN.

\subsubsection{Linguistic characteristics and verification depth}

Language and tone were compared among the Turkish groups only, since readability formulas and linguistic measures are language-specific and sentiment scores are not comparable across languages. The measures are sentence and word length, MATTR~\citep{covington2010} (50-token window, which reduces to the type--token ratio for shorter texts), the share of sentences with a passive verb (\emph{Voice=Pass} in Stanza~\citep{qi2020}), and the Ateşman readability score~\citep{atecsman1997}, checked against the Bezirci--Yılmaz formula~\citep{bezirciyilmaz2010}. Tone, an exploratory measure, is the sentiment polarity ($p_{\mathrm{pos}}-p_{\mathrm{neg}}$) estimated by XLM-T~\citep{barbieri2022}\footnote{\url{https://huggingface.co/cardiffnlp/twitter-xlm-roberta-base-sentiment}} from the title and first 128 tokens, which cover almost all of a DMM entry but only the opening of a longer report; as its sentiment fine-tuning did not include Turkish, it was applied through cross-lingual transfer. Verification depth was compared across all groups by length in words, characters, and sentences, the ratio of claim length to text length, and numeric tokens per 100 words; character and sentence counts are less affected than word counts by the agglutinative morphology of Turkish. These indicators describe the explanatory material, not the quality of the verification.

\subsection{Statistical procedures}
\label{sec:statistical_analysis}

Numerical variables were compared with Kruskal--Wallis tests ($\varepsilon^2$) and pairwise Mann--Whitney $U$ tests (Cliff's $\delta$~\citep{cliff1993}, Holm-adjusted $p$-values), and categorical variables with $\chi^2$ tests (Cramér's $V$). To examine whether group differences persist after adjustment for topic and period, document-level linear regressions were estimated for being rated \emph{false}, being rated \emph{false} or \emph{misleading}, $\log(1+\text{words})$, and, for Turkish documents only, sentiment polarity and Ateşman readability, without controls (M0), with topic fixed effects (M1, with unassigned documents as a separate category), and with topic and year fixed effects (M2, excluding the undated TR-State). The verdict models use documents with a substantive verdict (for the 12 FACTors reports with several claims, the verdict of the first claim) and are linear probability models, which remain estimable although TR-State rates every claim as false. HC3 standard errors~\citep{mackinnon1985} were used, with TR-IFCN as the reference group. Sensitivity analyses re-estimated the topic-adjusted models with all topic outliers assigned to their most similar topic, the polarity models with $\log(1+\text{words})$ as an additional control, and the comparisons involving TR-State with the dated groups restricted to 2022 onwards, the period of the DMM bulletins, recomputed responsiveness and verdict agreement at a similarity of 0.90, mapped \emph{Kısmen Yanlış} to \emph{false}, as in FACTurk, and restricted the models to Turkish documents. Entity recognition and sentiment were computed with OpenVINO, verified against PyTorch on sampled documents, a fixed random seed was used throughout, and the complete coefficient tables are provided with the analysis code.

These procedures treat claims or documents as independent, although documents are nested within organisations and each Turkish group comprises only one to three organisations. The $p$-values and intervals therefore overstate the precision of group differences, and cluster-robust inference is not feasible with so few organisations. Group differences are thus interpreted descriptively, through effect sizes and their consistency across organisations (\Cref{sec:orglevel}), and regression coefficients as adjusted descriptive contrasts rather than effects of IFCN membership or institutional type.

\section{Results}
\label{sec:results}

\subsection{Production}

\begin{figure}[ht]
\centering
\includegraphics[width=16cm]{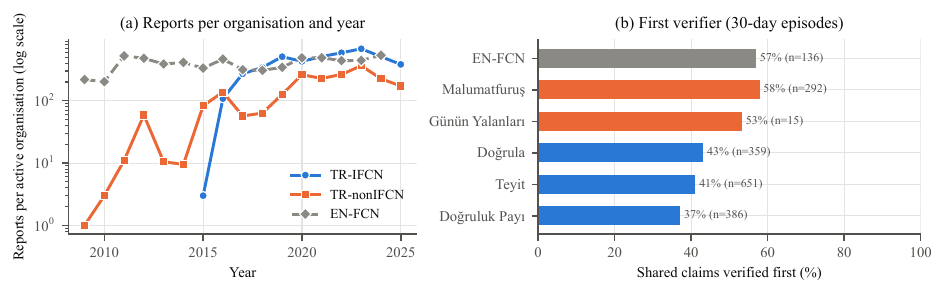}
\caption{Production and responsiveness to claims. (a) Annual reports per active organisation of each group, that is, reports divided by the number of organisations publishing in that year (log scale, partial final years omitted). (b) Share of shared claims verified first by each node within 30-day episodes ($n$ = clusters; Yalansavar has no such episodes).}
\label{fig:production}
\end{figure}

The temporal analyses cover the independent organisations only, as the DMM bulletins are undated. EN-FCN has the longest history, from 1995, and its much larger total output reflects its 39 organisations; per active organisation, TR-IFCN has published at a similar rate since 2018 (342--682 against 308--537 reports per organisation and year; \Cref{fig:production}a). TR-nonIFCN began publishing in 2009 and first peaked in 2016, whereas TR-IFCN began in 2015, overtook TR-nonIFCN in 2017, and peaked in 2023 with 2,046 reports. Over 2022--2024, the latest period covered by both FACTurk and FACTors, EN-FCN output grew by 32\%, from 15,831 to 20,944 reports (22\% per active organisation), whereas TR-IFCN output fell by 13\%, from 1,764 to 1,528, and TR-nonIFCN output by 43\%, from 791 to 451 (14\% per active organisation, after Günün Yalanları ceased publication in 2022); both Turkish groups declined further in 2025, to 1,149 and 344 reports. Output is concentrated in Teyit (55.3\% of TR-IFCN) and Malumatfuruş (78.9\% of TR-nonIFCN). Doğruluk Payı published in every month of its series and most evenly (coefficient of variation 0.13), and Teyit and Malumatfuruş in more than 90\% of months, whereas Yalansavar was active in 51\% of months, with ten dormant spells, and Günün Yalanları in 72\% before ceasing in July 2022, both with irregular output (1.50 and 1.64). The busiest months of the TR-IFCN organisations coincided with the 2023 earthquakes and general elections.

\subsection{Verdict distributions}
\label{sec:verdict_results}

\begin{figure}[ht]
\centering
\includegraphics[width=16cm]{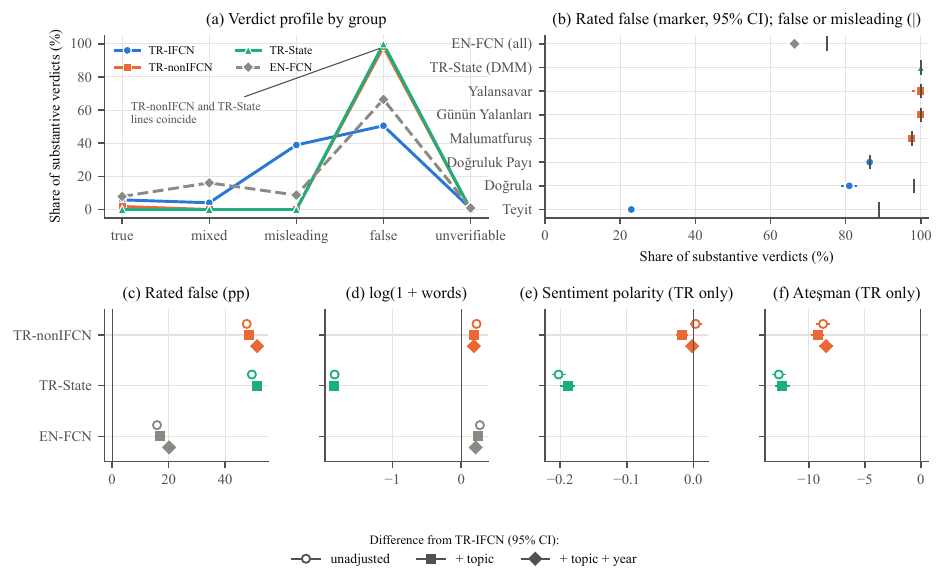}
\caption{Verdicts and adjusted group contrasts. (a) Verdict profiles of the groups (substantive verdicts). (b) Share of claims rated false per Turkish organisation and for EN-FCN, with 95\% Wilson intervals, and share rated false or misleading (|). (c--f) Differences from TR-IFCN estimated by linear regression without controls, with topic fixed effects, and with topic and year fixed effects (95\% intervals, HC3, reflecting document-level variability only); TR-State is absent from models with year controls, (d) compares word counts across languages, which agglutination lowers in Turkish, and (e) and (f) cover Turkish documents only.}
\label{fig:verdicts}
\end{figure}

The verdict distributions differ between groups ($V = 0.18$) and more strongly between the Turkish organisations ($V = 0.39$; \Cref{fig:verdicts}a, b). TR-State rates every claim as false and TR-nonIFCN 98.2\% of its labelled claims (the rest as true), whereas TR-IFCN and EN-FCN use broader repertoires (entropy 1.50 and 1.47 bits), with \emph{misleading} prominent in TR-IFCN (38.9\%, alongside 50.5\% \emph{false}, 5.8\% \emph{true}, and 4.1\% \emph{mixed}) and \emph{mixed} in EN-FCN (16.1\%, alongside 66.4\% \emph{false}, 8.7\% \emph{misleading}, and 7.9\% \emph{true}). This broader repertoire is largely Teyit's, which rates 23.0\% of claims as false and 65.9\% as misleading (88.9\% \emph{Yanlış} in its own labels), whereas Doğrula (81.0\%) and Doğruluk Payı (86.4\%) rate most claims as false; the rise in TR-IFCN's share of false verdicts after 2020 coincides with their entry into the data, while Teyit's own share remained at 14--36\%. Combining \emph{false} and \emph{misleading}, all Turkish organisations reject 86--100\% of claims, against 75.1\% for EN-FCN, which may indicate that they concentrate on clearly false claims, whereas EN-FCN also examines claims that call for more graded assessments; the data do not show how claims were selected.

\subsection{Overlapping claims}
\label{sec:overlap_results}

\begin{figure}[ht]
\centering
\includegraphics[width=16cm]{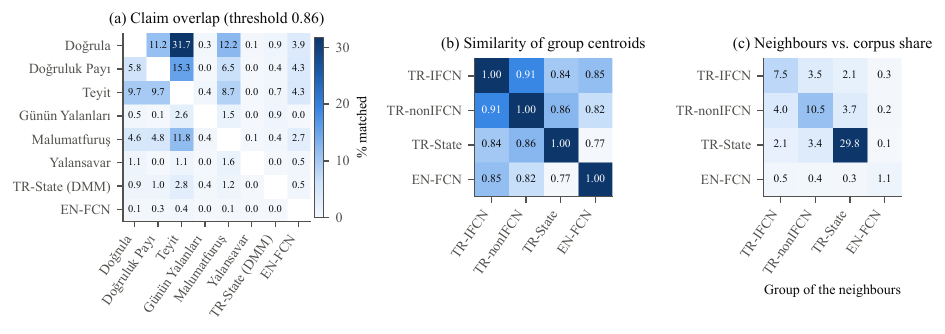}
\caption{Claim overlap and semantic similarity. (a) Share of the claims of the row node with at least one semantic counterpart in the column node (threshold 0.86; precision varies by combination, \Cref{tab:validation}). (b) Cosine similarity of group centroids of the document embeddings. (c) Group composition of each document's ten nearest neighbours relative to the group's share of the corpus.}
\label{fig:overlap}
\end{figure}

Identical claims are almost never shared (18 raw and 46 normalised matches, all between Turkish independent organisations). Semantic matching finds a limited overlap (\Cref{fig:overlap}a): 8.7\% of TR-IFCN claims have a counterpart in TR-nonIFCN, 4.3\% in EN-FCN, and 0.7\% in TR-State, and 13.4\% of TR-nonIFCN claims have one in TR-IFCN; overlap is highest within TR-IFCN, where 31.7\% of Doğrula's claims have a counterpart at Teyit. Accordingly, 24.3\% of TR-IFCN, 14.0\% of TR-nonIFCN, 2.5\% of TR-State, and 0.3\% of EN-FCN claims belong to clusters spanning several nodes. The shares depend on the threshold (e.g.\ 20.8\% at 0.80 and 4.6\% at 0.90 for TR-IFCN claims in TR-nonIFCN), but the ranking of the group combinations is the same at all three thresholds.

Precision depends strongly on the combination of groups (\Cref{tab:validation}): it is high between TR-nonIFCN and EN-FCN and within TR-IFCN, moderate between TR-IFCN and the other groups, and below one half within TR-nonIFCN and between TR-nonIFCN and TR-State. False matches are mostly short, headline-like claims about the same actor or event that make different assertions, or fragmentary claim texts. Precision rises with similarity, from 57--68\% below 0.90 to 81\% at 0.90--0.95 and 100\% above (pairs below 0.86, and thus the lower sensitivity threshold, were not annotated). Weighted by the number of MNN pairs, overall precision is 79\% (71\% unweighted, as the sample over-represents small combinations with low precision), so the overlap estimates involving TR-State and within TR-nonIFCN are inflated by false matches; recall was not assessed.

\begin{table}[ht]
\centering
\caption{Manual validation of node-level MNN claim pairs: decidable annotated pairs, precision (share referring to the same claim, weighted by sampling stratum) with 95\% stratified bootstrap interval, and number of node-level MNN pairs between the nodes of the two groups, used as weights for the overall precision. These counts exceed those of the group-level pairs (\Cref{tab:agreement}), since each pair of nodes is matched separately.}
\label{tab:validation}
\small
\begin{tabular}{llrrr}
\hline
Group A & Group B & Annotated & Precision (95\% CI) & MNN pairs \\
\hline
TR-IFCN & TR-IFCN & 25 & 0.84 [0.71, 0.96] & 1,058 \\
TR-IFCN & TR-nonIFCN & 28 & 0.76 [0.61, 0.92] & 836 \\
TR-IFCN & TR-State & 27 & 0.70 [0.51, 0.86] & 56 \\
TR-IFCN & EN-FCN & 23 & 0.76 [0.61, 0.89] & 386 \\
TR-nonIFCN & TR-nonIFCN & 17 & 0.47 [0.24, 0.71] & 17 \\
TR-nonIFCN & TR-State & 24 & 0.46 [0.29, 0.67] & 24 \\
TR-nonIFCN & EN-FCN & 25 & 0.88 [0.76, 1.00] & 108 \\
TR-State & EN-FCN & 4 & 0.75 [0.25, 1.00] & 4 \\
\hline
\multicolumn{2}{l}{All: unweighted / weighted} & 173 & 0.71 / 0.79 [0.72, 0.86] & 2,489 \\
\hline
\end{tabular}
\end{table}

Within 30-day episodes, Malumatfuruş most often verified shared claims first among the Turkish organisations, as did the aggregated EN-FCN node overall (\Cref{fig:production}b), which also reflects where claims originate: claims about events in Türkiye are likely to reach Turkish organisations first, and claims about international events organisations elsewhere. Follow-up verifications came within a median of 1--7 days in all groups, with negligible differences ($\varepsilon^2 = 0.009$). Across all matched records, including later recirculations, the median lag rises to 279 days for TR-nonIFCN against 17 for TR-IFCN, suggesting that TR-nonIFCN more often revisits older claims, although false matches between claims about recurring actors or events may also lengthen these lags, given the low precision within TR-nonIFCN. With clusters built at 0.90, Malumatfuruş and EN-FCN still most often verify first (61\% and 51\% of episodes), episode lags remain at 1--6 days for nodes with at least 50 clusters, and the all-records lag remains far longer for TR-nonIFCN (206 against 9 days).

On claims examined by two groups, the decision to reject a claim rarely differs, whereas the verdict category often does (\Cref{tab:agreement}). Binary agreement is 92--97\% for the combinations with sufficient pairs, but $\kappa$ is low because almost all claims are rejected by both sides: of the 578 TR-IFCN--TR-nonIFCN pairs, 559 were rejected by both, 2 by neither, and 17 by only one. The exact category agrees in only about half of these pairs ($\kappa = 0.01$; at most 0.06 for any combination), mostly because TR-IFCN, chiefly Teyit, rates as \emph{misleading} what the others rate as \emph{false} (240 pairs, 221 of them Teyit's), all \emph{Yanlış} in the organisations' own labels, so this reflects the finer classification, not different decisions. As about a quarter of these pairs and a third to a half of those involving TR-State refer to different claims, the rates are approximate, and the pairs involving TR-State are too few and imprecise to assess agreement. At 0.90, they are unchanged (98.0\% and 55.3\% for 356 TR-IFCN--TR-nonIFCN pairs).

\begin{table}[ht]
\centering
\caption{Verdict agreement on group-level MNN claim pairs: agreement on rejection (false or misleading versus true or mixed) with the rejection rate of each group and $\kappa$, and agreement on the exact substantive category. Pairs are those with a true, mixed, misleading, or false verdict on both sides; the exact agreement also includes the few pairs with an unverifiable verdict (at most two per combination). -- = $\kappa$ undefined because one group rejects all claims.}
\label{tab:agreement}
\small
\setlength{\tabcolsep}{4pt}
\begin{tabular}{llrrrrr}
\hline
Group A & Group B & Pairs & Binary agreement & Rejected A / B & $\kappa$ & Exact agreement \\
\hline
TR-IFCN & TR-nonIFCN & 578 & 97.1\% & 97.6\% / 98.8\% & 0.18 & 55.3\% \\
EN-FCN & TR-IFCN & 304 & 92.1\% & 92.8\% / 97.4\% & 0.17 & 48.7\% \\
EN-FCN & TR-nonIFCN & 90 & 94.4\% & 93.3\% / 98.9\% & 0.27 & 85.7\% \\
TR-IFCN & TR-State & 45 & 97.8\% & 97.8\% / 100\% & -- & 56.5\% \\
TR-State & TR-nonIFCN & 18 & 100\% & 100\% / 100\% & -- & 100\% \\
EN-FCN & TR-State & 4 & 75.0\% & 75.0\% / 100\% & -- & 75.0\% \\
\hline
\end{tabular}
\end{table}

\subsection{Thematic and semantic characteristics}
\label{sec:topics_results}

\begin{figure}[ht]
\centering
\includegraphics[width=16cm]{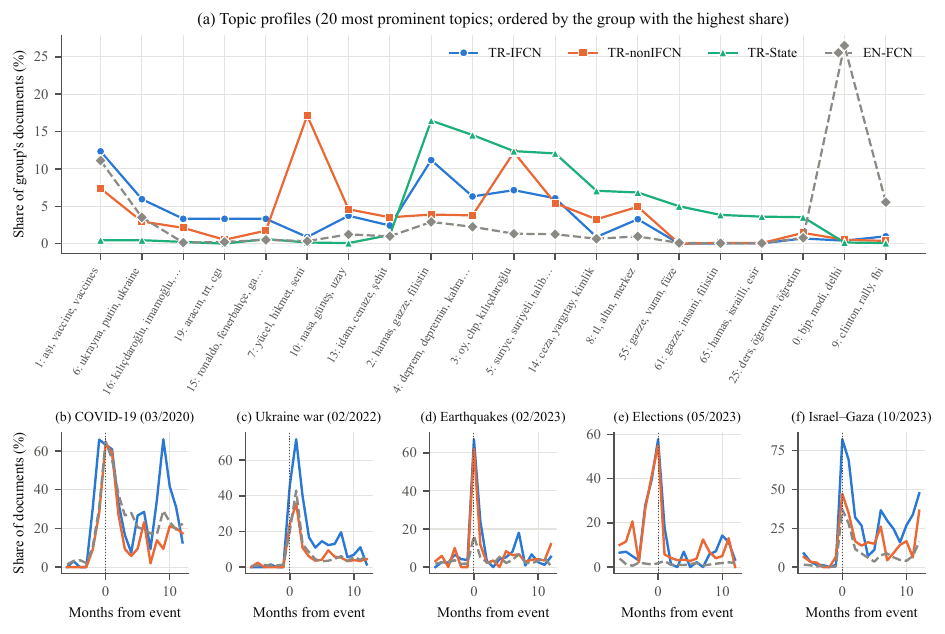}
\caption{Topics and event attention. (a) Share of each group's topic-assigned documents for the 20 most prominent topics, labelled by identifier and top terms. (b--f) Monthly share of topic-assigned documents belonging to event-related topics, from six months before to twelve months after each event (group colours as in a). All shares exclude the 42--53\% of documents not assigned to a topic.}
\label{fig:topics}
\end{figure}

The topic model identified 66 topics, 39 of which draw at least a tenth of their documents from each language, and was stable across seeds (adjusted Rand index 0.98--0.99). As 42--53\% of each group's documents were not assigned to a topic, the profiles describe the more clearly structured part of each group's output, and the high outlier share of TR-State may itself affect the comparison. TR-IFCN and TR-nonIFCN have similar topic profiles (JSD 0.15, 95\% CI [0.14, 0.17]), whereas TR-State diverges from both (0.35) and EN-FCN from all Turkish groups (0.38--0.65), partly owing to topics of other national contexts such as Indian politics (26.5\% of EN-FCN's topic-assigned documents; \Cref{fig:topics}a). TR-nonIFCN stands out with misattributed quotations and poems of literary figures (17.1\%), and TR-State with Israel's occupation of Gaza (28.9\% over four topics, three of which draw about half of their documents from the DMM) and the earthquakes (14.5\%); TR-State also has the least diverse agenda (normalised entropy 0.63, against 0.76--0.79). The Turkish independent groups shifted their attention sharply towards all five events (\Cref{fig:topics}b--f), with the related topics reaching 62--67\% of their topic-assigned documents in the month of the earthquakes and 55--58\% in that of the elections, against 16\% and 2\% for EN-FCN; these shares depend on the keyword-based identification of event topics and indicate relative shifts of attention. When all unassigned documents are assigned to their most similar topic, the event peaks are lower but the contrasts remain (48--56\% for the Turkish independent groups at the earthquakes against 12\% for EN-FCN), as do the similarity of the two independent groups (JSD 0.14), the divergence of TR-State and EN-FCN (0.34--0.58), and the least diverse agenda of TR-State (normalised entropy 0.70, against 0.83--0.87).

The entity measures were not validated on this corpus and indicate broad differences rather than exact prevalences. Persons are mentioned in only 19.9\% of TR-State documents, against 40.5--64.0\% in the other groups, but this reflects the brevity of the DMM entries: relative to text length, TR-State mentions persons most often (0.70 mentions per 100 words, against 0.21--0.35). Recep Tayyip Erdoğan is the most mentioned person in TR-IFCN and TR-State, and Mustafa Kemal Atatürk in TR-nonIFCN (9.8\%, ahead of Erdoğan with 9.5\%). The most distinctive entities are social media platforms for TR-IFCN, newspapers, Atatürk, and the Ottoman Empire for TR-nonIFCN, and Gaza, Palestine, Netanyahu, AFAD, and the Directorate of Communications for TR-State, whose entity mentions are also the most concentrated. All Turkish groups mention actors of the governing alliance more often than those of the opposition, with ratios of 1.12 (TR-IFCN), 1.26 (TR-nonIFCN), and 1.91 (TR-State); in the claims alone, the ratios are 0.77, 1.39, and 2.70, so that TR-IFCN's claims more often concern the opposition. TR-IFCN rejects 87.5\% of the claims in documents mentioning governing-alliance actors and 90.1\% of those mentioning the opposition, and the other groups almost all claims of either kind. These indicators describe whom the fact-checked claims concern, not an editorial stance.

The two independent Turkish groups are most similar to each other (centroid similarity 0.91), and TR-State is closer to them (0.84--0.86) than to EN-FCN (0.77), whereas TR-IFCN is about as close to EN-FCN (0.85) as to TR-State (0.84; \Cref{fig:overlap}b). The groups do not form separate semantic clusters (silhouette scores of $-0.03$ for all groups and $0.02$ for the Turkish groups), but documents are locally cohesive, their nearest neighbours belonging to their own group 7.5 (TR-IFCN), 10.5 (TR-nonIFCN), and 29.8 (TR-State) times more often than expected (\Cref{fig:overlap}c). In the hierarchical clustering of organisations, all Turkish organisations except Yalansavar form a block, joined first by Myth Detector, which shares a cluster with 27 of the 39 English-language organisations in the four-cluster solution, whereas Yalansavar clusters with Australian Associated Press, Science Feedback, First Check, and THIP Media. TR-State is closer to TR-nonIFCN than to TR-IFCN (centroid similarity 0.861 against 0.843; difference 0.018, 95\% CI $[0.012, 0.023]$), and TR-nonIFCN documents are more over-represented among its nearest neighbours (3.4 against 2.1 times their corpus share).

\subsection{Linguistic characteristics and verification depth}

Within the Turkish groups (\Cref{tab:language}), TR-IFCN writes the shortest sentences and the most readable texts ($\delta = 0.33$ and $0.58$ for the Ateşman score against TR-nonIFCN and TR-State), with moderate effect sizes ($\varepsilon^2$ of 0.14--0.17 for sentence length, word length, and readability); the Bezirci--Yılmaz formula likewise rates the TR-IFCN texts as the easiest but places TR-nonIFCN and TR-State close together. TR-State uses the longest words and the passive voice most often ($\varepsilon^2 = 0.13$), consistent with a formal, impersonal style, whereas its higher MATTR is an artefact of short texts: among documents of at least 50 words, its median (0.890) equals that of TR-IFCN (0.889).

\begin{table}[ht]
\centering
\caption{Median linguistic properties of the Turkish groups' documents. Higher Ateşman scores indicate easier texts, and higher Bezirci--Yılmaz scores harder texts.}
\label{tab:language}
\small
\setlength{\tabcolsep}{4pt}
\begin{tabular}{lrrrrrr}
\hline
Group & Sentence length & Word length & MATTR & Passive sentences & Ateşman & Bezirci--Yılmaz \\
\hline
TR-IFCN & 14.5 & 6.50 & 0.889 & 54.5\% & 48.0 & 17.5 \\
TR-nonIFCN & 18.5 & 6.35 & 0.878 & 42.9\% & 40.1 & 21.7 \\
TR-State & 17.0 & 6.93 & 0.913 & 71.4\% & 34.3 & 21.5 \\
\hline
\end{tabular}
\end{table}

\begin{figure}[ht]
\centering
\includegraphics[width=16cm]{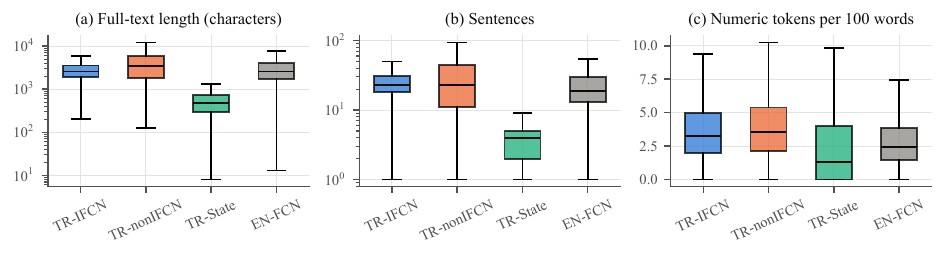}
\caption{Verification-depth indicators by group: (a) text length in characters and (b) number of sentences (log scales), and (c) numeric tokens per 100 words (whiskers at 1.5 IQR; outliers omitted).}
\label{fig:depth}
\end{figure}

The most pronounced differences concern verification depth (\Cref{fig:depth}). TR-State documents have a median of 59 words in four sentences, against 333--444 words in 19--23 sentences in the other groups ($|\delta| > 0.89$); the median claim is 16\% as long as the text (3\% elsewhere), and they contain fewer numbers, so the DMM bulletins present refutations rather than document the verification. In characters and sentences, EN-FCN reports are of similar length to those of TR-IFCN.

Most TR-IFCN and TR-nonIFCN documents are classified as neutral (86.6\% and 76.8\%), whereas 44.5\% of TR-State documents are negative, and its polarity is clearly more negative than that of TR-IFCN ($\delta = 0.51$) and TR-nonIFCN ($\delta = 0.48$). Since the model was neither fine-tuned nor validated on Turkish fact-checks, in which negative wording often stems from the refuted claim, these results are exploratory. Part of the contrast reflects text length, as the short DMM entries consist largely of the claim and the verdict statement: controlling for $\log(1+\text{words})$ reduces the difference from TR-IFCN from $-0.20$ to $-0.14$, which nevertheless remains clearly negative.

\subsection{Organisation-level consistency and adjusted contrasts}
\label{sec:orglevel}

\Cref{tab:orglevel} shows whether the group differences hold for every organisation. The uniform verdicts of TR-State and TR-nonIFCN are shared by all their organisations, whereas the graded verdicts of TR-IFCN are mainly Teyit's, and Doğruluk Payı and Doğrula rate most claims as false. The brevity of the DMM bulletin entries is consistent, as their median of 59 words lies far below that of every independent organisation. By contrast, readability and sentence length overlap between the organisations of the two independent groups (Yalansavar writes more readable texts than Doğruluk Payı), and the negative tone of TR-State is shared by Günün Yalanları, so these differences are not specific to IFCN membership or to the state-run source.

\begin{table}[ht]
\centering
\caption{Key outcomes per Turkish organisation: documents, shares of claims rated false and rejected (false or misleading) among substantive verdicts, and median words, sentence length, and Ateşman score and mean sentiment polarity of the documents.}
\label{tab:orglevel}
\footnotesize
\setlength{\tabcolsep}{3.5pt}
\begin{tabular}{llrrrrrrr}
\hline
Organisation & Group & Documents & False (\%) & Rejected (\%) & Words & Sentence length & Ateşman & Polarity \\
\hline
Teyit & TR-IFCN & 5,754 & 23.0 & 88.9 & 321 & 13.4 & 50.3 & $-0.19$ \\
Doğruluk Payı & TR-IFCN & 3,137 & 86.4 & 86.4 & 381 & 16.4 & 43.2 & $-0.14$ \\
Doğrula & TR-IFCN & 1,519 & 81.0 & 98.2 & 257 & 14.5 & 47.2 & $-0.17$ \\
\cmidrule{1-9}
Malumatfuruş & TR-nonIFCN & 4,228 & 97.6 & 97.6 & 517 & 18.6 & 40.5 & $-0.14$ \\
Günün Yalanları & TR-nonIFCN & 938 & 100.0 & 100.0 & 144 & 19.0 & 36.2 & $-0.33$ \\
Yalansavar & TR-nonIFCN & 190 & 100.0 & 100.0 & 1,019 & 15.7 & 46.5 & $-0.08$ \\
\cmidrule{1-9}
DMM & TR-State & 2,775 & 100.0 & 100.0 & 59 & 17.0 & 34.3 & $-0.37$ \\
\hline
\end{tabular}
\end{table}

Controlling for topic and year changes the group contrasts little (\Cref{fig:verdicts}c--f). Relative to TR-IFCN, the probability of a \emph{false} verdict is 47.6--51.3 percentage points higher for TR-nonIFCN, 49.5--51.3 for TR-State, and 15.9--20.2 for EN-FCN, but only 8.7--14.3 and 10.5--12.9 points higher for TR-nonIFCN and TR-State when \emph{false} and \emph{misleading} are combined, so the contrast lies mainly in the manipulation types underlying \emph{misleading}. TR-State texts remain about 84\% shorter after topic adjustment, and the lower readability of TR-nonIFCN and TR-State and the more negative tone of TR-State change little, while topic and year explain only a modest share of the variation ($R^2$ for false verdicts rises from 0.03 to 0.10). With all topic outliers assigned to their most similar topic, the verdict, length, and readability contrasts of the Turkish groups change little, whereas the tone contrast of TR-State weakens ($-0.13$ instead of $-0.19$) and the verdict contrasts of EN-FCN change more (e.g.\ 22.2 instead of 16.9 points for being rated \emph{false}). Restricting the dated groups to 2022 onwards, the period of the DMM bulletins, reduces but does not remove the verdict contrasts of TR-State (43.7 instead of 49.5 points for being rated \emph{false}), leaves its distinct agenda unchanged (JSD 0.33--0.35 from the independent groups and 0.63 from EN-FCN; normalised entropy 0.63 against 0.71--0.78), and makes its ratio of governing-alliance to opposition actors stand out even more (1.91, against 0.96 for TR-IFCN and 1.16 for TR-nonIFCN). Mapping \emph{Kısmen Yanlış} to \emph{false} (93.6\% instead of 86.4\% false for Doğruluk Payı) lowers the false-verdict contrasts by about two points, and Turkish-only models change those of TR-nonIFCN and TR-State by at most five points. The contrasts are thus not explained by topic or period, but, given the clustering of documents within organisations and the organisation-level results, they cannot be attributed to group membership.

\section{Discussion and conclusion}
\label{sec:discussion}

The Turkish fact-checking ecosystem is heterogeneous, differing less in the topics that organisations cover than in how they classify and substantiate their verdicts. The two independent groups have similar agendas, verify shared claims within days of one another when they address them at the same time, and respond similarly to domestic events, but differ in the continuity of their output and in the granularity of their verdicts. This difference concerns the classification of rejected claims rather than the decision to reject them, on which matched claims agree in 97.1\% of cases (92--97\% for the combinations of groups with sufficient pairs), an agreement largely expected given that almost all claims are rejected ($\kappa$ of 0.17--0.27) and that about a quarter of the matched pairs refer to different claims. The \emph{misleading} category of Teyit and Doğrula derives from the manipulation types they publish, which the other organisations do not provide, and the differentiated repertoire is largely Teyit's, so IFCN accreditation does not entail a uniform verdict practice. In the light of the IFCN Code of Principles, which emphasises methodological transparency, a differentiated rating scale makes distinctions between kinds of inaccuracy explicit, whereas the readability advantage of TR-IFCN is not consistent across its organisations and cannot be attributed to IFCN membership.

The DMM differs in kind. Its median of 59 words, claim-to-text ratio of 16\%, and few numerical details indicate that its bulletins announce refutations rather than document verification, which limits the evidence available to readers. Its agenda, centred on Israel's occupation of Gaza, the earthquakes, migration, elections, and public institutions, and its high ratio of governing-alliance to opposition actors (1.91, and 2.70 in the claims) may reflect the communication priorities of a state institution, consistent with critical discussions of its role~\citep{guden2026}, although content-based measures cannot establish intent. Not all of these features are specific to a state-run source: its negative tone and low readability are shared by Günün Yalanları, and its overlap with the independent organisations is small and partly based on imprecise matches.

Several limitations apply beyond the caveats noted with the results. The units and periods differ across datasets, the DMM data lack dates, and the verdict comparisons depend on the harmonisation of different rating schemes. Claim matching has moderate overall precision (79\%), and the validation sample is small and was annotated by a single annotator. The topic, entity, and sentiment measures were not validated against human annotations on this corpus, the political-actor indicators rely on a predefined list, and EN-FCN does not distinguish IFCN from EFCSN affiliation. Some DMM entries contain little beyond a verdict statement in the extracted text, which may contribute to their brevity. Finally, documents are treated as independent despite their clustering within one to three organisations per Turkish group, so the $p$-values and intervals overstate precision, and group differences cannot be separated from organisation-specific practices.

Overall, the clearest distinction in the Turkish ecosystem is the brevity of the DMM's refutations, followed by the uniform \emph{false} verdicts of the DMM and the non-signatories, whereas the differentiated repertoire of the IFCN signatories rests largely on one organisation. These findings describe the organisations studied rather than effects of IFCN membership or institutional type. The study provides a comparative baseline and a reusable analytical pipeline; future work could improve claim matching for short, headline-like claims, validate the automated measures against human annotations, examine transparency on sources, funding, and corrections, and follow the ecosystem as it evolves.

\section*{Declaration of generative AI and AI-assisted technologies}

During the preparation of this work, the author used Claude Opus 5.5 to develop the analysis code and to proofread the manuscript. After using this tool, the author reviewed and edited the content as needed and takes full responsibility for the content of the publication.

\section*{Data availability statement}

The analysis code, configuration files, manual validation annotations, and derived result tables are available at \url{https://github.com/altuncu/turkish-factchecking-analysis}.

\end{document}